\documentclass{article}

     \PassOptionsToPackage{numbers, compress}{natbib}

\usepackage[main, final]{neurips_2026}

\usepackage[utf8]{inputenc} 
\usepackage[T1]{fontenc}    
\usepackage{hyperref}       
\usepackage{url}            
\usepackage{booktabs}       
\usepackage{multirow}       
\usepackage{amsfonts}       
\usepackage{amssymb}        
\usepackage{nicefrac}       
\usepackage{microtype}      
\usepackage[table]{xcolor}  
\usepackage{amsmath}
\usepackage{graphicx}
\usepackage[normalem]{ulem}
\usepackage{wrapfig}
\usepackage{placeins}
\usepackage{wrapfig}
\usepackage{caption}
\usepackage{algorithm}
\usepackage{algpseudocode}
\usepackage{tikz}

\usepackage{adjustbox}
\usepackage[table]{xcolor}
\usepackage{changepage}
\usepackage{makecell}
\usetikzlibrary{positioning, arrows.meta, decorations.pathreplacing, calc, fit, backgrounds}

\newcommand{\abbr}{CC-GS}
\newcommand{\methodName}{Context Compositing}

\title{\abbr: Low-Memory 3D Gaussian Splatting Training via CPU-GPU Block-Wise Context Compositing}

\author{%
  \textbf{Jian Xu}$^{1}$ \quad \textbf{Siyi Wu}$^{1}$ \quad \textbf{Yi Li}$^{2}$ \quad \textbf{Bingzhe Li}$^{2}$ \quad \textbf{Sian Jin}$^{3}$ \\
  \textbf{Wei Niu}$^{4}$ \quad \textbf{Sheng Di}$^{5}$ \quad \textbf{Yuede Ji}$^{1}$ \quad \textbf{Miao Yin}$^{1}$ \\
  $^{1}$The University of Texas at Arlington \enspace $^{2}$The University of Texas at Dallas \enspace $^{3}$Temple University \\
  $^{4}$University of Georgia \quad $^{5}$Argonne National Laboratory \\
  \texttt{\{jxx3451, sxw8121\}@mavs.uta.edu} \quad \texttt{\{yi.li3, bingzhe.li\}@utdallas.edu} \\
  \texttt{sian.jin@temple.edu} \quad \texttt{wniu@uga.edu} \quad \texttt{sdi1@anl.gov} \\
  \texttt{\{yuede.ji, miao.yin\}@uta.edu}
}

\begin{document}

\maketitle

\begin{abstract}
Training a single 3D Gaussian Splatting (3DGS) scene routinely requires tens of gigabytes of GPU memory, placing standard 3DGS training beyond many low-memory GPU budgets commonly found on laptops and edge devices. 
Existing low-memory approaches mainly follow two directions: block-wise training and frustum-culling-based host offloading. 
Block-wise methods train spatial blocks independently and merge them afterward. 
However, because 3DGS renders each image through depth-ordered alpha compositing over all visible Gaussians, independent block training reduces optimization to block-local objectives, thereby losing full-image loss supervision. 
Frustum-culling-based host offloading retains full-image loss supervision by jointly rendering all visible Gaussians while uploading only the view-visible subset to the GPU. However, its GPU memory consumption still scales 
with the size of the visible set, which can exceed the memory budget of low-end GPUs for dense scenes or wide-coverage views. 
We propose \abbr{}, a low-memory block-wise 3DGS training framework based on CPU-GPU block-wise context compositing, 
featuring three key designs. \textit{i) Block-wise context compositing}: \abbr{} partitions Gaussians into capacity-bounded 
blocks and represents non-optimized visible blocks using cached per-pixel color and residual transmittance, with depth used only for ordering, 
enabling full-image loss supervision while processing one capacity-bounded block at a time. \textit{ii) Two-pass block-wise training}: 
each training view is processed through a lightweight context pass for caching compositing context and a differentiable block-optimization 
pass for updating individual blocks. \textit{iii) Asynchronous CPU-GPU execution}: \abbr{} overlaps block gathering, host-device transfers, 
rendering, backpropagation, gradient offloading, and CPU-side updates through an asynchronous CPU-GPU pipeline. 
Experiments on standard 3DGS benchmarks show that \abbr{} keeps the measured peak GPU memory below 2\,GB for all evaluated scenes 
while matching the rendering quality of standard 3DGS. Compared with standard 3DGS, \abbr{} incurs at most a $1.54\times$ dataset-level 
training slowdown.

\end{abstract}
\section{Introduction}
\label{Introduction}
\begin{figure}[h]
    \centering
    \includegraphics[width=\linewidth]{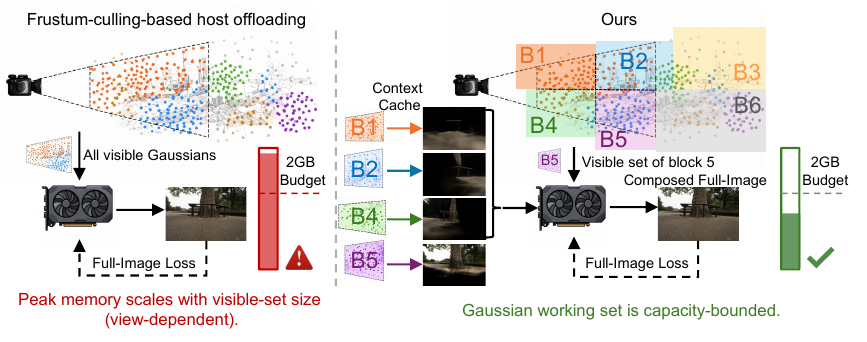}
    \vspace{-7mm}
\caption{
\abbr{} shrinks the GPU training unit from the full view-visible set to a capacity-bounded block. Unlike frustum-culling-based offloading, whose memory scales with view coverage, \abbr{} optimizes one block at a time and uses cached context to preserve full-image loss supervision.}
    \label{fig:teaser}
    \vspace{-4mm}
\end{figure}
3D Gaussian Splatting (3DGS)~\cite{kerbl20233d} has become a dominant
representation for novel view synthesis, combining photorealistic rendering
quality with real-time rendering speed. Training 3DGS, however, is
memory-intensive: standard training keeps per-Gaussian parameters, gradients,
and optimizer states on the GPU, and additionally allocates view-dependent
rendering intermediates for backpropagation~\cite{zhao2024scaling3dgaussiansplatting,zhao2026clm,lee2026gs}. 
With millions of Gaussians per scene, this
GPU footprint routinely reaches tens of gigabytes, creating a substantial barrier for memory-constrained training settings~\cite{mallick2024taming,zhang2026gaussians}.

Existing methods that reduce GPU residency during training follow a common intuition: keeping only a subset 
of Gaussians on the GPU at a time. \textit{Divide-and-conquer} 
methods~\cite{lin2024vastgaussian, liu2024citygaussian,chen2024dogs,wu2025blockgaussian,hung2025lobe} partition 
the scene into spatial blocks and train each block independently before merging them afterward. This reduces the GPU 
working set to a block-sized subproblem. However, because each 3DGS image is formed by compositing all visible Gaussians, 
each block is optimized in isolation from the others. As a result, full-image loss supervision is replaced by a collection of block-local
objectives, which can lead to cross-block inconsistencies in the merged model~\cite{liuholistic,xu2026cag,wang2025consistency,lee2026gs}.


A more faithful strategy -- \textit{frustum-culling-based host offloading}~\cite{zhao2026clm,lee2026gs} 
keeps the full Gaussian set in host memory and uploads only the Gaussians visible to the current view. 
Because all visible Gaussians are still rendered together, this approach retains
full-image loss supervision. 
However, frustum culling~\cite{gribb2001fast} removes only invisible Gaussians and does not explicitly bound the visible set itself. 
Consequently, dense scenes or wide-coverage views can still expose a large fraction of Gaussians, 
causing GPU memory usage to exceed low-memory budgets~\cite{zhao2026clm,lee2026gs}.

Together, these methods expose a fundamental unresolved challenge: how to retain full-image loss supervision without treating the entire
view-visible Gaussian set as the GPU-resident training unit. To address this and enable high-quality 3DGS training on \textit{strict low-GPU-memory}
hardware, we revisit the alpha-compositing~\cite{porter1984compositing} rule used in 3DGS rendering~\cite{kerbl20233d}. 
We observe that the alpha-blending rule is compositional. For each pixel,
a consecutive segment of the depth-ordered compositing sequence can be compactly
summarized by two per-pixel quantities: accumulated color and residual
transmittance. With an associated per-pixel depth value used for ordering, such
summaries can be recomposed with their surrounding context using the same
front-to-back compositing rule.

Building on this observation, we propose \abbr{}, a low-GPU-memory block-wise
3DGS training method with three key designs:

\begin{itemize}
\item \textbf{Block-wise context compositing.}
\abbr{} partitions Gaussians into capacity-bounded blocks and loads only the
target block into GPU memory during optimization. The remaining visible
blocks are represented using cached per-pixel color, residual
transmittance, and depth, enabling full-image loss supervision while processing one capacity-bounded block
at a time.

\item \textbf{Two-pass block-wise training.}
Each training view is processed in two passes: (1) a lightweight
gradient-free context pass that renders visible blocks and caches their
compositing context, and (2) a differentiable block-optimization pass that
loads and optimizes one block at a time using the cached context. Gaussian
parameters and optimizer states are stored in host memory, with parameter
updates performed on the CPU.

\item \textbf{Pipelined asynchronous CPU-GPU execution.}
To mitigate the overhead introduced by repeated block-wise processing and
data movement, \abbr{} employs an asynchronous CPU-GPU pipeline that overlaps
block gathering, host-device transfers, rendering, backpropagation, gradient
offloading, and CPU-side updates.
\end{itemize}

We conduct comprehensive experiments on standard 3DGS benchmarks. The results
show that \abbr{} keeps measured peak GPU memory below 2\,GB on every
evaluated scene while matching the rendering quality of standard 3DGS.
Compared with standard 3DGS, \abbr{} incurs at most a $1.54\times$
dataset-level slowdown, whereas prior offloading baselines~\cite{zhao2026clm,lee2026gs} can still exceed
this memory budget on dense or wide-coverage scenes.

\section{Background and Related Work}

\subsection{3D Gaussian Splatting}

3D Gaussian Splatting (3DGS)~\cite{kerbl20233d} encodes the target scene
with a collection of anisotropic 3D Gaussians. Each Gaussian $G_i$ is described
by its 3D position $\boldsymbol{\mu}_i$, covariance $\boldsymbol{\Sigma}_i$
(parameterized by rotation and scaling in practice), learned opacity
$o_i \in [0,1]$, and view-dependent color $\mathbf{c}_i \in \mathbb{R}^3$.
Its spatial distribution is defined as
\vspace{-4pt}
\begin{equation}
G(\mathbf{x}) = \exp\left(-\frac{1}{2}(\mathbf{x}-\boldsymbol{\mu})^\top
\boldsymbol{\Sigma}^{-1}(\mathbf{x}-\boldsymbol{\mu})\right),
\label{eq:gaussian}
\end{equation}
where $\mathbf{x}$ is a 3D position.
For each training view, 3DGS frustum-culls Gaussians, projects visible ones
to 2D splats, and sorts the splats covering each pixel front-to-back. For pixel
$p$, let $G_i'$ be the value of the $i$-th projected Gaussian at $p$, and
$\alpha_i=o_iG_i'$ its rendering opacity. The pixel color is alpha-blended as
\vspace{-4pt}
\begin{equation}
C_p = \sum_{i} \mathbf{c}_i \alpha_i T_i,
\qquad
T_i = \prod_{j=1}^{i-1}(1 - \alpha_j),
\label{eq:alphablending}
\end{equation}%
where $T_i$ is the transmittance of the $i$-th Gaussian, computed from
preceding Gaussians' rendering opacities.
This compositing underpins our block-wise reformulation
in Sec.~\ref{sec:algorithm}.

Training proceeds by minimizing a photometric loss between rendered and
ground-truth images, with Gaussian parameters updated via gradient descent.
An adaptive densification procedure periodically clones, splits, or prunes
Gaussians based on gradient statistics, causing the scene's total Gaussian
count to grow over the course of training.

\subsection{Memory-Efficient 3DGS Training}

\paragraph{Compact 3DGS Representations.}
Compact 3DGS methods are not primarily low-memory training systems, but can reduce training memory by shrinking the optimized Gaussian state.
These methods mainly reduce either the number
of Gaussians or the per-Gaussian state. The former controls densification to
grow fewer redundant primitives~\cite{kim2024color,cheng2024gaussianpro,
liu2024atomgs,mallick2024taming,pateux2025bogauss}, simplifies or sparsifies
the Gaussian set through sampling, pruning, or optimization-based
simplification~\cite{fang2024mini,fan2024lightgaussian,zhang2025gaussianspa},
or organizes Gaussians into anchor-based~\cite{lu2024scaffold,wang2024contextgs,chen2024hac,zhang2025sogs}, hierarchical~\cite{kerbl2024hierarchical,huang2025hierarchical,tang2024hisplat,zhang2024gaussianforest}, or level-of-detail
structures~\cite{ren2024octree,yang2025virtualized}. The latter compresses
per-Gaussian attributes, such as view-dependent appearance parameters, SH
coefficients, or full Gaussian parameter vectors, using more compact
representations~\cite{lee2024compact,papantonakis2024reducing,
navaneet2024compgs,niedermayr2024compressed,girish2024eagles}.
However, compaction does not by itself change the training residency pattern: standard training still keeps or materializes the
parameters, gradients, optimizer states, and rendering intermediates of the
current model on the GPU together. \abbr{} is orthogonal to these methods by bounding the GPU-resident training unit via block-wise execution.

\paragraph{Reducing GPU Residency During Training.}
Another line of work changes the training residency pattern itself by
avoiding keeping all Gaussians resident on the GPU. One approach is to
partition the scene into spatial blocks or sub-scenes.
VastGaussian~\cite{lin2024vastgaussian}, CityGaussian~\cite{liu2024citygaussian},
DOGS~\cite{chen2024dogs}, and BlockGaussian~\cite{wu2025blockgaussian} follow
this divide-and-conquer strategy, while LoBE-GS~\cite{hung2025lobe} further
studies load imbalance across blocks. These methods reduce the GPU working set
to a block-sized subproblem. Optimizing each block in isolation replaces full-image loss supervision with a collection of block-local
objectives, often requiring special boundary handling when independently
trained blocks are merged~\cite{liuholistic,xu2026cag,wang2025consistency,lee2026gs}.
Frustum-culling-based host offloading methods such as CLM~\cite{zhao2026clm}
and GS-Scale~\cite{lee2026gs} take a different approach. They offload the
dominant SH coefficients and their optimizer states to host memory, while
keeping the remaining Gaussian parameters and optimizer states on the GPU. For
each training view, the view-visible subset of the offloaded states is
transferred back to the GPU, enabling all visible Gaussians to be jointly
rendered and optimized and thus retaining full-image loss supervision. However,
the GPU memory footprint still scales with the view-visible set, because dense
or wide-coverage views materialize more visible states and rendering
intermediates on the GPU, which can exceed the target budget on GPU-memory-limited devices. 
Splaxel~\cite{jia2026splaxel} preserves global consistency across scene
partitions by exchanging locally rendered pixel contributions and
compositing them in depth order.

\abbr{} develops this compositing principle for low-memory CPU-GPU execution,
using spatial partitioning as an execution mechanism rather than
as a decomposition of the training objective. It retains full-image loss supervision while reducing the GPU training unit from the
full view-visible set to a capacity-bounded block, making it complementary to representation-level
compaction and distinct from frustum-culling-based offloading.

\section{Methodology}
\abbr{} substantially reduces the Gaussian working set on the GPU during 3DGS training by combining capacity-bounded 
spatial partitioning, block-wise context compositing, and an asynchronous CPU-GPU execution scheme. 
Instead of loading all Gaussians visible to a training view onto the GPU, \abbr{} processes the view-visible subset of one spatial block at a time. 
For each training view, a lightweight context preparation pass renders each
visible block in isolation without gradients and caches its block-local
per-pixel color, residual transmittance, and depth value.
A subsequent block-optimization pass loads one block at a time as the target
block, re-renders it with gradients, composes its output with the cached
contexts of the other blocks in per-pixel depth order, and computes the loss on
the resulting full-image prediction.
The asynchronous CPU-GPU execution scheme overlaps block preparation, data movement, 
GPU computation, gradient offloading, and CPU-side updates to hide the overhead introduced by block-wise execution.

\subsection{\methodName{} for 3DGS Training}
\label{sec:algorithm}

\paragraph{Spatial Partitioning.}
We build a KD-tree over Gaussian centers by recursively splitting
over-capacity nodes at the count median along the longest spatial axis until
each leaf contains at most $N_{\mathrm{cap}}$ Gaussians. The leaves form capacity-bounded spatial
blocks $\{\mathcal{B}_k\}_{k=1}^{K}$.
For a sampled view $v$, frustum culling~\cite{gribb2001fast,akenine2019real}
is applied to each block, and only its view-visible subset is processed.
As densification and pruning change the Gaussian set, blocks exceeding
$N_{\mathrm{cap}}$ are dynamically re-partitioned by the same rule.

\begin{figure}[t]
\vspace{-2mm}
    \centering
    \includegraphics[width=1\linewidth]{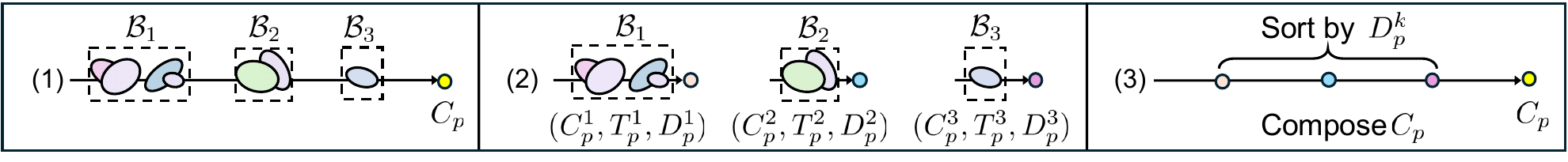}
    \caption{Compositional structure of alpha-blending in 3DGS. 
    (1) Partition Gaussians into disjoint spatial blocks. 
    (2) Render each visible block to obtain per-pixel color, residual
    transmittance, and depth. 
    (3) Composite block-level results in depth order to obtain the final per-pixel color.}
    \label{fig:principle}
     \vspace{-3mm}
\end{figure}

\noindent\textbf{\methodName{} Formulation.}
The blocks serve as execution units rather than independent sub-scenes.
As illustrated in Fig.~\ref{fig:principle}, our method couples them through
context compositing: per-block rendering results are summarized per pixel and
then composited in depth order to form the full-image prediction. 
Splaxel~\cite{jia2026splaxel} uses per-partition,
per-pixel summaries for global compositing and gradient computation in
distributed 3DGS training. We adapt this compositing principle to memory-bounded
single-GPU training: cached summaries of non-target blocks provide context,
while one capacity-bounded block is optimized at a time under full-image
supervision.
Formally, for a pixel $p$ and a visible block $\mathcal{B}_k$, let the
Gaussians covering $p$ be evaluated in within-block front-to-back depth order.
Rendering $\mathcal{B}_k$ with unit incoming transmittance yields its color
contribution and residual transmittance:
\begin{equation}
C_p^k =
\sum_{i \in \mathcal{B}_k}
\mathbf{c}_i \alpha_i
\prod_{j<i}(1-\alpha_j),
\qquad
T_p^k =
\prod_{i \in \mathcal{B}_k}(1-\alpha_i).
\end{equation}%
Here $C_p^k$ is the color contributed by $\mathcal{B}_k$, and $T_p^k$ is the residual transmittance after compositing this block. The notation $j<i$ refers to
Gaussians preceding $i$ in the within-block order at pixel $p$.

To order block summaries, we also compute an opacity-weighted partial depth:
\begin{equation}
D_p^k =
\sum_{i \in \mathcal{B}_k}
d_i \alpha_i
\prod_{j<i}(1-\alpha_j).
\end{equation}
Here $d_i$ denotes the inverse view-space depth of Gaussian $i$. The scalar $D_p^k$ is
used only as a block-level ordering key at pixel $p$, rather than as a
supervised or normalized depth map.

Given the summaries $(C_p^k,T_p^k,D_p^k)$ of visible blocks, context
compositing is performed at the block level. For each pixel, we sort the blocks
by $D_p^k$ in descending order and re-index them as $k=1,\ldots,R$ in front-to-back block order.
Gaussian extents can cross partition boundaries, so
contributions from different blocks may interleave along the same viewing ray.
In such cases, block-wise compositing provides an approximation to standard
3DGS rendering. Appendix~\ref{app:compositing_approximation} discusses the
equivalence conditions and empirical effects.
The final pixel color is
\vspace{-2pt}
\begin{equation}
C_p =
\sum_{k=1}^{R}
C_p^k
\prod_{m=1}^{k-1} T_p^m .
\label{eq:block_comp}
\end{equation}
In Eq.~\eqref{eq:block_comp}, $k$ denotes this sorted per-pixel block order,
not the original spatial block index.
Each term uses the color summary of one
block, weighted by the residual transmittance of preceding blocks. Thus, non-target blocks can provide cached context during optimization, while
only the target block needs to be re-rendered with gradients. This motivates
the following two-pass training. A visualization of these cached per-block
summaries is provided in App.~\ref{app:vis_context}.

\begin{figure}[t]
    \centering
    \includegraphics[width=1\linewidth]{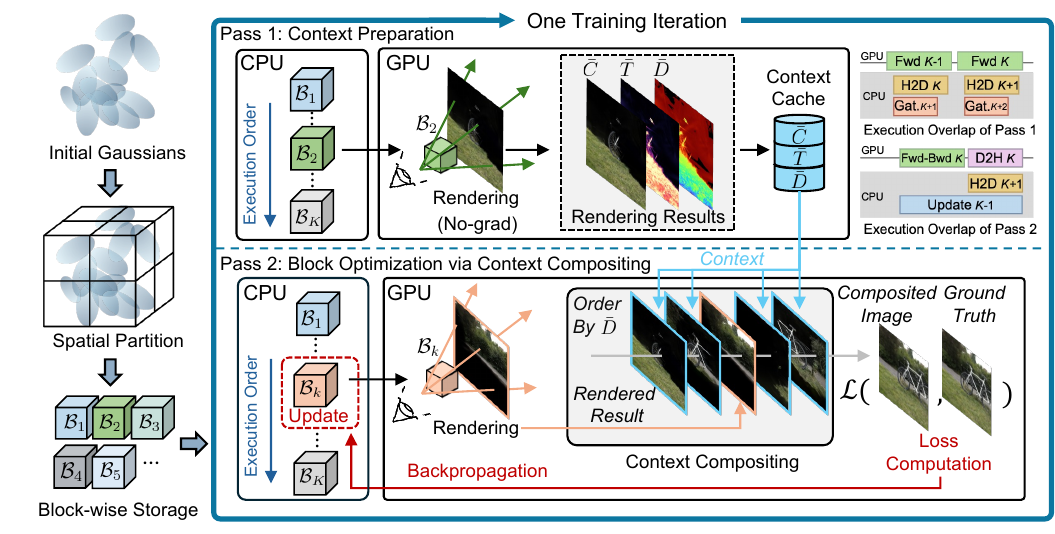}
    \vspace{-6mm}
    \caption{Overview of \abbr{}. Each iteration first prepares view-specific
    context from all visible blocks, then revisits the blocks one at a time for
    context-composited optimization, keeping only one block's Gaussian state
    resident on the GPU.}
    \label{fig:framework}
    \vspace{-8pt}
\end{figure}

\noindent\mbox{\textbf{Two-Pass Training.}}
We implement Eq.~\eqref{eq:block_comp} with the following two-pass
procedure.
Fig.~\ref{fig:framework} gives a schematic overview of the workflow, while
Alg.~\ref{alg:loa} details the procedure for one sampled view.

\noindent$\blacktriangleright$~\textit{Pass 1: Context Preparation.}
Each view-visible block subset is rendered without gradients to produce
$(\bar{C}^k,\bar{T}^k,\bar{D}^k)$, which forms the cached context for the
current view. Since no computation graph is recorded, this pass is lightweight.

\noindent$\blacktriangleright$~\textit{Pass 2: Block Optimization via Context Compositing.}
Each block is revisited as the target block and rendered with gradient
tracking, producing differentiable outputs $(C^k,T^k)$. These outputs replace
the cached target-block summaries in Eq.~\eqref{eq:block_comp}, while all other
contexts remain fixed. The cached depths $\{\bar{D}^j\}_{j=1}^{K}$ provide the
per-pixel block order for recomposition. The recomposed image is compared with
the ground truth, so gradients are computed only for the target block. After
backpropagation, these gradients are copied back to host memory and applied by
the CPU-side optimizer.

\begin{wrapfigure}{r}{0.53\textwidth}
\begin{minipage}{\linewidth}
\captionof{algorithm}{\abbr~Block-wise Training}
\label{alg:loa}
\vspace{-6pt}
\hrule

\footnotesize
\begin{algorithmic}[1]
\Require $\mathcal{P}$, $\mathcal{V}$, capacity $N_{\mathrm{cap}}$, loss $\mathcal{L}$

\State Partition $\mathcal{P}\!\to\!\{\mathcal{B}_k\}_{k=1}^{K}$ under $N_{\mathrm{cap}}$

\For{each iteration}
    \State Sample view $v \in \mathcal{V}$
    \State $\mathcal{S}_k(v)\gets\textsc{FrustumCull}(\mathcal{B}_k,v)$ for all $k$
    \For{$k=1$ to $K$} \Comment{\textcolor{gray}{Pass 1: Context Preparation}}
        \State \textsc{Load} $\mathcal{S}_k(v)$ to GPU
        \State $(\textcolor{blue}{\bar{C}^k}, \textcolor{blue}{\bar{T}^k}, \textcolor{blue}{\bar{D}^k})
        \gets \textsc{Render}(\mathcal{S}_k(v), v)$
        \State Cache $(\textcolor{blue}{\bar{C}^k}, \textcolor{blue}{\bar{T}^k}, \textcolor{blue}{\bar{D}^k})$ on GPU
    \EndFor

    \For{$k=1$ to $K$} \Comment{\textcolor{gray}{Pass 2: Block Optimization}}
        \State \textsc{Load} $\mathcal{S}_k(v)$ to GPU
        \State $(\textcolor{red}{C^k}, \textcolor{red}{T^k})
        \gets \textsc{Render}(\mathcal{S}_k(v), v)$
        \State $\widehat{C}^{(k)} \gets
        \textsc{Compose}\big(
        (\textcolor{red}{C^k},\textcolor{red}{T^k},\textcolor{blue}{\bar{D}^k}),
        \textcolor{blue}{(\bar{C},\bar{T},\bar{D})}_{j\neq k}\big)$
        \State $\mathcal{L}_k \gets \mathcal{L}(\widehat{C}^{(k)})$
        \State Backpropagate $\mathcal{L}_k$ and update $\mathcal{B}_k$ on CPU
    \EndFor

    \State Re-partition blocks whose sizes exceed $N_{\mathrm{cap}}$
\EndFor
\end{algorithmic}
\hrule
\vspace{-8pt}
\end{minipage}
\vspace{-8pt}
\end{wrapfigure}

\paragraph{Context Cache Footprint.}
The cached context is compact. For each visible block, it contains the
per-pixel summaries $(C^k,T^k,D^k)$, i.e., five scalars per pixel: three for
$C^k$, one for $T^k$, and one for $D^k$. For a view with $M$ visible blocks
and resolution $H\times W$, this costs $5MHW$ scalars, only $(5/3)M$ times an
RGB image. This image-level cache is much smaller than the view-visible Gaussian
parameters, whose footprint grows with the number of visible Gaussians.

\noindent\textbf{Backpropagation.}
During a target-block update, only the rendering outputs of the target block
are differentiable. The cached summaries of the other blocks provide fixed
context for recomposition. For compactness, we define the accumulated
transmittance before block $\mathcal{B}_k$ and the color context after it as
\begin{equation}
\Lambda_p^k =
\prod_{m<k} T_p^m,
\qquad
\Phi_p^k =
\sum_{\ell>k}
C_p^\ell
\prod_{s<\ell,\,s\neq k} T_p^s .
\end{equation}
For a Gaussian $i\in\mathcal{B}_k$, the recomposed pixel color depends on its
parameters only through $C_p^k$ and $T_p^k$. Applying the chain rule gives
\vspace{-3pt}
\begin{equation}
\frac{\partial C_p}{\partial \alpha_i}
=
\Lambda_p^k
\frac{\partial C_p^k}{\partial \alpha_i}
+
\Phi_p^k
\frac{\partial T_p^k}{\partial \alpha_i},
\qquad
\frac{\partial C_p}{\partial \mathbf{c}_i}
=
\Lambda_p^k
\frac{\partial C_p^k}{\partial \mathbf{c}_i}.
\end{equation}
Here all block indices follow the sorted per-pixel compositing order in
Eq.~\eqref{eq:block_comp}. The context terms $\Lambda_p^k$ and $\Phi_p^k$ are
computed from cached non-target blocks and are treated as constants during this
update. The image loss provides $\partial\mathcal{L}/\partial C_p$ at each
pixel, which is backpropagated only through the currently optimized block.

\paragraph{Implications.}
This block-wise formulation remains compatible with the standard 3DGS training
recipe, including pruning, adaptive density control, and learning-rate
scheduling. 
The statistics required by density
control are accumulated across blocks, so these global training decisions do
not require all Gaussians to be differentiable on the GPU at the same time.
The additional rendering and data-movement overhead introduced by this
two-pass process is handled by the asynchronous CPU-GPU execution scheme
described next.

\subsection{Pipelined CPU-GPU Asynchronous Parameter Update}
\label{sec:pipeline}

\begin{figure}[b]
  \centering
  \includegraphics[width=1\textwidth]{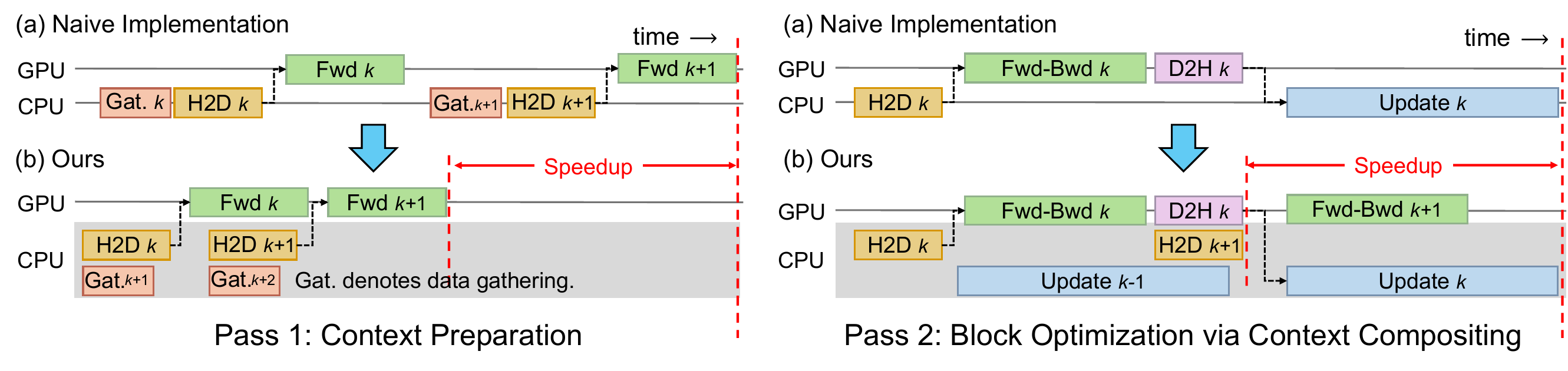}
  \vspace{-10pt}
\caption{Execution timeline of the asynchronous pipeline in the two passes.
Pass 1 overlaps data gathering, H2D transfer of block data, and no-gradient
forward rendering. Pass 2 overlaps rendering/backpropagation, D2H transfer of
gradients, and CPU-side updates. H2D and D2H denote host-to-device and
device-to-host transfer, respectively; $k$ denotes the $k$-th block.}
  \label{fig:timeline}
  \vspace{-5pt}
\end{figure}

The two-pass design in Sec.~\ref{sec:algorithm} gives each block update full-image loss supervision through block-wise context compositing,
but a synchronous implementation would expose substantial CPU-GPU transfer latency and GPU idle time. \abbr{} hides these
costs behind GPU computation through a pipelined CPU-GPU execution scheme.

\paragraph{Block-Wise Overlap.}
Fig.~\ref{fig:timeline} shows the asynchronous schedule. A naive
implementation serializes block gathering, H2D transfer, GPU
rendering/backpropagation, gradient offloading, and CPU-side updates, while
\abbr{} schedules these stages across CPU and GPU streams to hide data movement
and CPU-side work behind GPU computation.
Pass~1 has no backward stage, so the schedule overlaps forward rendering of
block $k$ with gathering and H2D preparation for block $k\!+\!1$. Pass~2
additionally overlaps rendering/backpropagation on block $k$ with gradient
writeback for block $k\!-\!1$ and preparation for block $k\!+\!1$. With two
block-sized GPU buffers, one for the block being processed and one for
prefetching the next block, the GPU can proceed without waiting for CPU-side
gathering or updates.

\begin{figure}[tb]
    \centering
    \begin{minipage}[t]{0.58\linewidth}
        \centering
        \includegraphics[width=\linewidth]{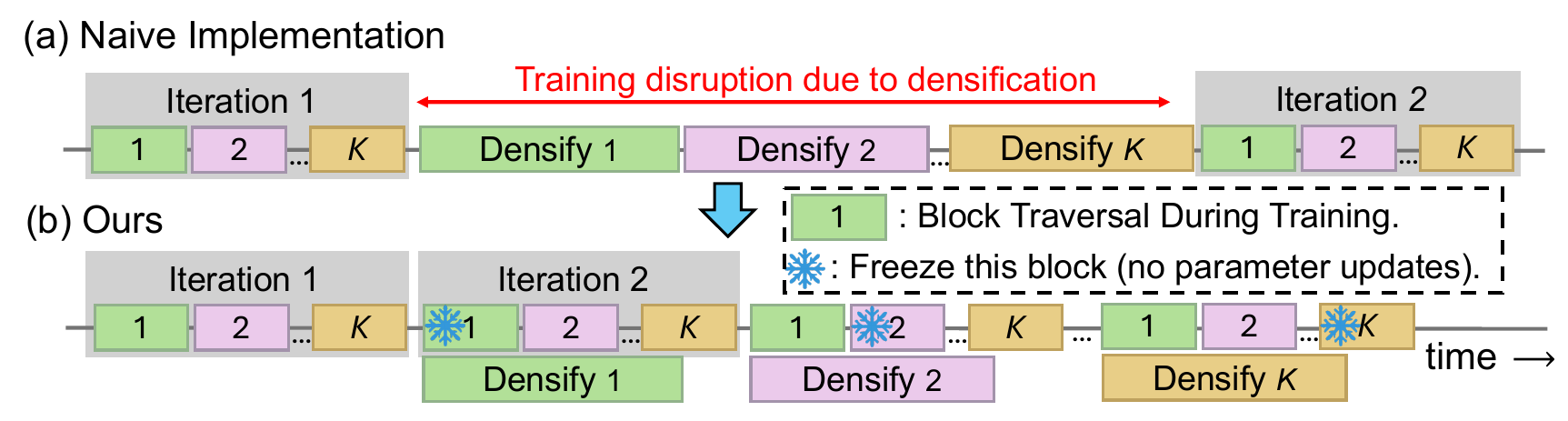}
        \vspace{-2pt}
        \centerline{\small (a) Asynchronous densification}
    \end{minipage}
    \hfill
    \begin{minipage}[t]{0.4\linewidth}
        \centering
        \includegraphics[width=\linewidth]{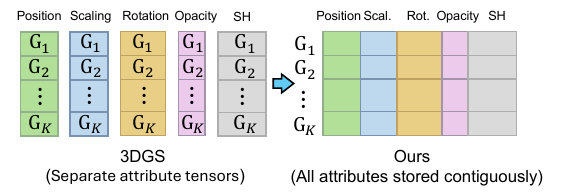}
        \vspace{-2pt}
        \centerline{\small (b) Streaming-friendly layout}
    \end{minipage}
    \caption{System optimizations for pipelined block-wise training.
    (a) Asynchronous densification avoids pipeline stalls by freezing only the affected block
    while densifying its copy in the background.
    (b) The streaming-friendly data layout packs Gaussian attributes into contiguous
    per-Gaussian rows to reduce visible-subset gathering overhead.}
    \label{fig:system_optimizations}
    \vspace{-4mm}
\end{figure}

\paragraph{Asynchronous Densification.}
The asynchronous pipeline above handles regular block updates, but densification
requires separate treatment. In standard 3DGS training, it is triggered every
100 iterations during early training. Since densification changes Gaussian
counts and optimizer states, a synchronous implementation would
repeatedly interrupt the pipeline and introduce substantial overhead.
As shown in Fig.~\ref{fig:system_optimizations}(a), \abbr{} avoids blocking the main
pipeline through asynchronous densification. 
When density control is triggered for a block, the block is frozen in the main
pipeline: it still provides rendering context, but is skipped for differentiable
updates while a separate copy is densified in the background. Once
densification finishes, the densified copy replaces the frozen block and
resumes normal training. Since each block is frozen only briefly, the effect is limited to a small
fraction of block updates while densification stalls are removed.

\paragraph{Streaming-Friendly Data Layout.}
The asynchronous pipeline can hide CPU-side work only if block gathering,
gradient writeback, and CPU-side optimizer updates fit within the GPU
computation window. Otherwise, these memory accesses become exposed on the
critical path, starving the GPU and breaking the intended overlap. This makes
CPU-side data layout critical for pipelined block-wise training.
In the default 3DGS layout, Gaussian attributes are stored in separate tensors,
so each visible subset requires multiple attribute-wise gathers, scattered
gradient writes, and optimizer accesses. As shown in
Fig.~\ref{fig:system_optimizations}(b), we reduce this overhead by packing all
attributes of each Gaussian into a single row-major block buffer
$\Theta_k \in \mathbb{R}^{n_k \times D}$ for each block $\mathcal{B}_k$.
With this layout, gathering a visible subset becomes a single row gather, and
gradient writeback and CPU-side optimizer updates are applied to the same rows
in place, keeping CPU-side work efficient enough to overlap with GPU computation.

\section{Experiments}
\subsection{Experimental Setup}
\label{sec:setup}
\noindent\textbf{Datasets and Baselines.}
We evaluate on 13 scenes from three widely used benchmarks:
Mip-NeRF\,360~\cite{Barron_2022_CVPR} (5 outdoor + 4 indoor),
Tanks \& Temples~\cite{Knapitsch2017} (2 scenes), and
Deep Blending~\cite{DeepBlending2018} (2 scenes).
Following prior work, outdoor scenes are trained at $4\times$
downsampled resolution and indoor scenes at $2\times$. For fairness, we
do not modify the standard 3DGS evaluation protocol: each dataset uses
its original train/test split, and each scene keeps the same input
resolution across all compared methods. We compare against standard 3DGS,
CLM~\cite{zhao2026clm}, and GS-Scale~\cite{lee2026gs}, which are the
closest frustum-culling-based host offloading baselines to our method.

\noindent\textbf{Evaluation Metrics.}
We report PSNR, SSIM~\cite{wang2004image}, and LPIPS~\cite{zhang2018unreasonable} for rendering quality. For memory, we report
the peak GPU memory usage during training, measured at the device level using
NVIDIA NVML. For efficiency, we report total wall-clock training time,
including data loading. For completeness, we also report peak CPU memory usage on Mip-NeRF 360 in
App.~\ref{app:cpu_memory}.

\noindent\textbf{Implementation Details.}
All experiments are conducted on a workstation equipped with an NVIDIA GeForce
RTX 4090 GPU, an Intel Xeon w5-3435X CPU, and a PCIe Gen4 connection.
All methods follow the standard 3DGS training protocol unless otherwise stated,
and baseline-specific memory-management strategies are adopted from their
official implementations. We use a block capacity of $N_{\mathrm{cap}}=0.8$M
Gaussians by default.

\subsection{Experimental Results}
\paragraph{Peak GPU Memory During Training.}
\begin{figure}[t]
    \centering
    \includegraphics[width=1\linewidth]{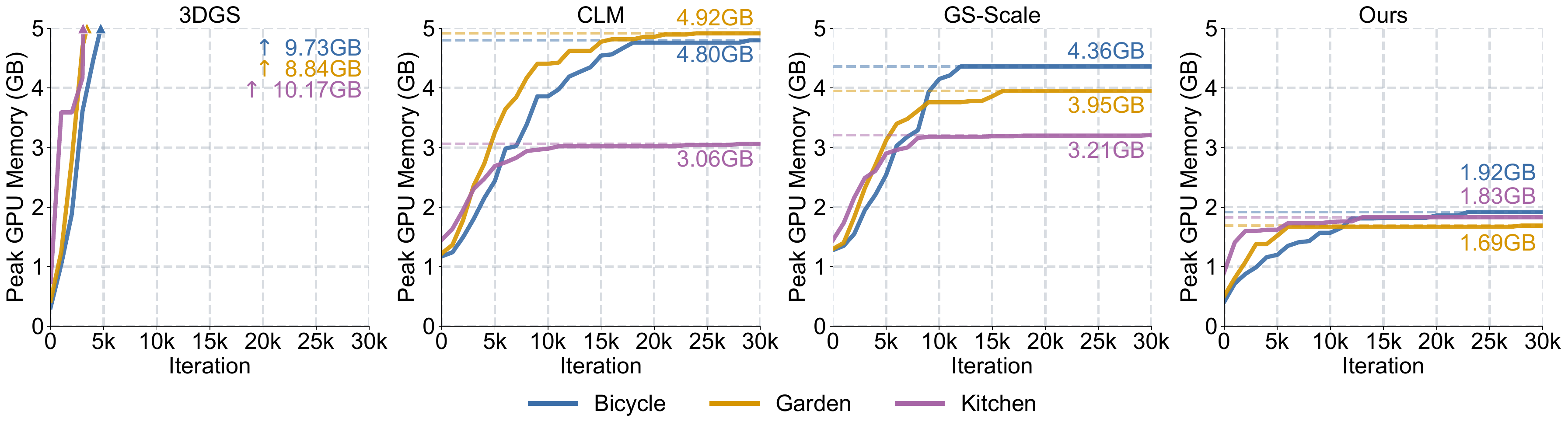}
    \vspace{-15pt}
    \caption{Running peak GPU memory (GB, lower is better) during training on \textit{Bicycle}, \textit{Garden},
    and \textit{Kitchen}, comparing standard 3DGS, GS-Scale, CLM, and our method.}
    \label{fig:mem_cummax}
    \vspace{-4pt}
\end{figure}
\begin{table}[t]
    \vspace{-8pt}
    \centering
    \caption{Peak GPU memory usage during training across all datasets (GB, lower is better)}
    \label{tab:mem_all}
\footnotesize
\setlength{\tabcolsep}{3pt}
\renewcommand{\arraystretch}{1.15}
\resizebox{\linewidth}{!}{%
\begin{tabular}{c|*{9}{c}|*{2}{c}|*{2}{c}}
 & \multicolumn{9}{c|}{Mip-NeRF 360}
 & \multicolumn{2}{c|}{\shortstack{Tanks \&\\ Temples}}
 & \multicolumn{2}{c}{Deep Blending} \\
Method
 & bicycle & stump & garden & treehill & flowers
 & kitchen & room & counter & bonsai
 & truck & train
 & drjohnson & playroom \\
\hline
3DGS
 & 9.73 & 8.13 & 8.84 & 6.40 & 6.10
 & 10.17 & 6.02 & 10.85 & 6.86
 & 5.08 & 4.97
 & 10.53 & 6.08 \\
CLM
 & 4.80 & 3.56 & 4.92 & 3.43 & 3.53
 & 3.06 & 2.29 & 2.27 & 2.07
 & 2.92 & 2.42
 & 4.07 & 2.63 \\
GS-Scale
 & 4.36 & 3.43 & 3.95 & 3.13 & 3.21
 & 3.21 & 2.23 & 2.32 & 2.15
 & 2.83 & 2.73
 & 4.39 & 2.53 \\
\hline
\rowcolor{orange!15}
Ours
 & \textbf{1.92} & \textbf{1.63} & \textbf{1.69}
 & \textbf{1.55} & \textbf{1.73}
 & \textbf{1.83} & \textbf{1.80} & \textbf{1.66}
 & \textbf{1.44}
 & \textbf{1.49} & \textbf{1.78}
 & \textbf{1.98} & \textbf{1.72} \\
\end{tabular}%
}
    \vspace{-12pt}
\end{table}
\abbr{} substantially reduces the GPU memory required for 3DGS training
compared with existing offloading-based baselines by differentiating only one
capacity-bounded block at a time while using cached context to preserve the
full-image loss.
Fig.~\ref{fig:mem_cummax} plots the running peak GPU memory during training
on three scenes. Standard 3DGS rapidly exceeds 5\,GB early in training, while
CLM, GS-Scale, and \abbr{} operate in a much lower memory regime. Among these
low-memory methods, \abbr{} further reduces peak memory, with its curve
remaining below 2\,GB across all three scenes. On \textit{Bicycle} and
\textit{Garden}, \abbr{} uses less than half of CLM's peak memory
(1.92 vs. 4.80\,GB and 1.69 vs. 4.92\,GB, respectively).
Tab.~\ref{tab:mem_all} further reports the peak GPU memory across all
13 scenes. \abbr{} consistently achieves substantially lower peak training
memory than the baselines while keeping the measured peak below 2\,GB in every
case.

\paragraph{Reconstruction Quality.}
\begin{table*}[b]
    \centering
    \caption{Reconstruction quality averaged per dataset. 
    The rightmost columns report each method's overall average minus that of
    standard 3DGS.}
    \label{tab:quality}
\footnotesize
\setlength{\tabcolsep}{3pt}
\renewcommand{\arraystretch}{1.15}
\resizebox{\linewidth}{!}{%
\begin{tabular}{c|ccc|ccc|ccc|ccc}
Method & \multicolumn{3}{c|}{Tanks \& Temples} & \multicolumn{3}{c|}{Deep Blending} & \multicolumn{3}{c|}{Mip-NeRF 360} & \multicolumn{3}{c}{$\Delta$ vs 3DGS (avg)} \\
 & PSNR$\uparrow$ & SSIM$\uparrow$ & LPIPS$\downarrow$ & PSNR$\uparrow$ & SSIM$\uparrow$ & LPIPS$\downarrow$ & PSNR$\uparrow$ & SSIM$\uparrow$ & LPIPS$\downarrow$ & PSNR$\uparrow$ & SSIM$\uparrow$ & LPIPS$\downarrow$ \\
\hline
3DGS & 23.81 & 0.850 & 0.170 & 29.72 & 0.903 & 0.241 & 27.44 & 0.814 & 0.217 & +0.00 & +0.000 & +0.000 \\
CLM & 23.81 & 0.845 & 0.181 & 29.62 & 0.905 & 0.244 & 27.39 & 0.814 & 0.218 & -0.05 & -0.000 & +0.003 \\
GS-Scale & 23.80 & 0.852 & 0.172 & 29.70 & 0.906 & 0.237 & 27.71 & 0.814 & 0.200 & +0.18 & +0.001 & -0.012 \\
\hline
\rowcolor{orange!15} Ours & 23.76 & 0.848 & 0.169 & 29.75 & 0.912 & 0.242 & 27.36 & 0.808 & 0.218 & -0.06 & -0.003 & +0.001 \\
\end{tabular}%
}

    \vspace{-10pt}
\end{table*}
While keeping peak training memory below 2\,GB, \abbr{} maintains
reconstruction quality comparable to standard 3DGS. Tab.~\ref{tab:quality}
reports per-dataset averages of PSNR, SSIM, and LPIPS.
Compared with standard 3DGS, CLM, GS-Scale, and \abbr{} all preserve
reconstruction quality within a small margin. CLM and GS-Scale preserve the
original full-image loss by jointly rendering all Gaussians visible to the
current view. In contrast, \abbr{} further introduces block-wise execution, but
still computes the loss on a recomposed full-image prediction by combining the
block being optimized with cached context from the other visible blocks.
Therefore, unlike divide-and-conquer training, \abbr{} avoids reducing training
to block-local objectives, which explains its stable reconstruction quality.
The full per-scene breakdown is provided in
App.~\ref{app:per_scene_quality}.

\begin{wrapfigure}{r}{0.5\textwidth}
    \centering
    \vspace{-6pt}
    \includegraphics[width=\linewidth]{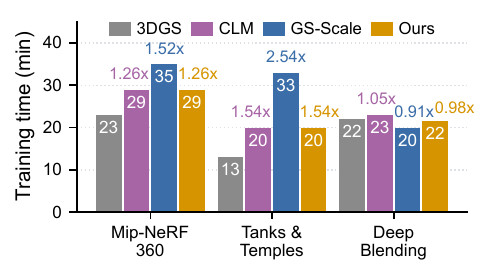}
    \vspace{-7mm}
    \caption{End-to-end training time across datasets. \abbr{} adds modest
    overhead over 3DGS but avoids GS-Scale's large slowdowns on Mip-NeRF 360 and
    Tanks \& Temples.}
    \label{fig:speed}
    \vspace{-12pt}
\end{wrapfigure}

\paragraph{Training Time.}
\abbr{} incurs modest training-time overhead over standard 3DGS.
Fig.~\ref{fig:speed} compares training time across datasets.
On Mip-NeRF 360 and Tanks \& Temples, \abbr{} is $1.26\times$ and
$1.54\times$ slower than standard 3DGS, respectively, matching CLM and
remaining faster than GS-Scale on both datasets. On Deep Blending, \abbr{}
is comparable to standard 3DGS and CLM, while GS-Scale is slightly faster.
This efficiency is enabled by the system design in Sec.~\ref{sec:pipeline}:
block-wise overlap, asynchronous densification, and the streaming-friendly
data layout together hide most overhead that block-wise training would
otherwise expose. The remaining overhead mainly comes from the gradient-free
context preparation pass, which is lightweight. GS-Scale slows more on dense
scenes, consistent with its sensitivity to the size of the view-visible set.
\subsection{Ablation Study}
\label{sec:ablation}

We organize the ablations around the three roles of \abbr{}. First, we test
whether the core algorithmic components are necessary for preserving
full-image supervision and the memory bound. Second, we sweep the block
capacity to evaluate peak-memory control and its runtime cost. Finally, we
ablate the runtime pipeline components that make block-wise training
practical.

\paragraph{Context Compositing and Dynamic Block Maintenance.}
\begin{wraptable}{r}{0.5\textwidth}
\vspace{-12pt}
\centering
\caption{Component ablation on \textit{Bicycle}. Peak memory is reported in GB.
We ablate context compositing and re-partitioning from the full method.}
\vspace{-4pt}
\label{tab:ablation_algo}
\footnotesize
\setlength{\tabcolsep}{2.5pt}
\renewcommand{\arraystretch}{1.05}
\begin{tabular}{@{}c|cccc@{}}
Variant & PSNR$\uparrow$ & SSIM$\uparrow$ & LPIPS$\downarrow$ & Peak Mem$\downarrow$ \\
\hline
Full (Ours) & 25.10 & 0.756 & 0.220 & 1.92 \\
w/o context comp. & 19.06 & 0.484 & 0.417 & 1.63 \\
w/o re-partitioning & 25.02 & 0.762 & 0.219 & 3.35 \\
\end{tabular}
\vspace{-8pt}
\end{wraptable}
Tab.~\ref{tab:ablation_algo} ablates the two key components of \abbr{} on the
challenging \textit{Bicycle} scene. Without context compositing, training
reduces to optimizing each block under block-local supervision. Peak memory
remains low, but PSNR drops by 6.04\,dB, confirming that the full-image loss
recomposed from cached context is essential to preserving quality. Without
re-partitioning, reconstruction quality remains close to the full method, but
peak memory grows from 1.92\,GB to 3.35\,GB as densification causes some blocks
to exceed the capacity bound. Thus, context compositing preserves quality, while re-partitioning prevents
densification from violating the capacity constraint behind memory control.

\paragraph{Block Capacity as a Peak-Memory Knob.}
\begin{wraptable}{r}{0.5\textwidth}
\vspace{-12pt}
\centering
\caption{Effect of block capacity on \emph{Bicycle}. Peak memory is reported
in GB and runtime in minutes.}
\label{tab:ablation_capacity}
\scriptsize
\setlength{\tabcolsep}{2.5pt}
\renewcommand{\arraystretch}{1.05}
\begin{tabular}{@{}c|cccccc@{}}
Capacity & \#Blocks & Peak Mem$\downarrow$ & Time$\downarrow$ & PSNR$\uparrow$ & SSIM$\uparrow$ & LPIPS$\downarrow$ \\
\hline
0.4M & 16 & 1.52 & 47 & 25.10 & 0.753 & 0.221 \\
0.6M & 12 & 1.68 & 34 & 25.09 & 0.752 & 0.222 \\
0.8M & 8 & 1.92 & 24 & 25.10 & 0.756 & 0.220 \\
1.2M & 6 & 2.14 & 18 & 25.10 & 0.754 & 0.220 \\
\end{tabular}
\vspace{-8pt}
\end{wraptable}

Tab.~\ref{tab:ablation_capacity} shows that block capacity is the main knob
for peak-memory control under a fixed rendering configuration. Reducing
capacity from $1.2$M to $0.4$M lowers peak memory from $2.14$\,GB to
$1.52$\,GB, but increases runtime from 18 to 47 minutes due to more blocks and
streaming work. PSNR, SSIM, and LPIPS remain close across the sweep, suggesting
that capacity mainly sets the memory-runtime trade-off rather than
reconstruction quality. The default $0.8$M setting keeps peak memory below
2\,GB and is used in the main results.

\paragraph{Runtime Pipeline Components.}
\begin{wrapfigure}{r}{0.35\textwidth}
\vspace{-12pt}
\centering
\includegraphics[width=\linewidth]{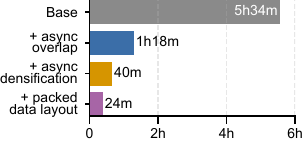}
\vspace{-16pt}
\caption{Runtime pipeline ablation on \emph{Bicycle}. Bars report total training time.}
\label{fig:ablation_pipeline}
\vspace{-16pt}
\end{wrapfigure}
Block-wise full-image supervision adds data movement and CPU-side bookkeeping,
making a naive implementation slow. Fig.~\ref{fig:ablation_pipeline}
decomposes this overhead on \emph{Bicycle}. The Base version uses separate
block tensors, synchronous transfers, and immediate structural updates, taking
$5$h$34$m. Asynchronous overlap reduces runtime to $1$h$18$m, asynchronous
densification further reduces it to 40 minutes, and packed block layout brings
it to 24 minutes. Together, these components make block-wise supervision
practical in wall-clock time.
\section{Conclusion, Limitations, and Broader Impact}
\label{sec:conclusion}

CC-GS introduces a low-memory 3DGS training method by partitioning Gaussians
into capacity-bounded blocks and differentiating one target block at a time.
By recomposing the target block with cached context, CC-GS computes the loss on
a recomposed full-image prediction while bounding the GPU-resident Gaussian
working set. The remaining overhead mainly comes from the additional
gradient-free context preparation pass and the increased number of block
operations when smaller capacities are used. As a result, lower memory usage
can require longer training time.
Context staleness and temporary block freezing can affect
optimization; App.~\ref{app:staleness_limitations} evaluates these effects and
discusses memory and runtime limitations.
Future work will explore more efficient
block streaming and context preparation. By lowering training-time memory
requirements, CC-GS can make dense 3D reconstruction more accessible on
memory-constrained hardware, while requiring responsible use in
privacy-sensitive scenes.

\begin{ack}
We thank the NVIDIA Academic Research Program for its support. We declare no competing interests.
\end{ack}

\bibliographystyle{plainnat}
\bibliography{references}

@InProceedings{Barron_2022_CVPR,
    author    = {Barron, Jonathan T. and Mildenhall, Ben and Verbin, Dor and Srinivasan, Pratul P. and Hedman, Peter},
    title     = {{Mip-NeRF 360}: Unbounded Anti-Aliased Neural Radiance Fields},
    booktitle = {Proceedings of the IEEE/CVF Conference on Computer Vision and Pattern Recognition (CVPR)},
    month     = {June},
    year      = {2022},
    pages     = {5470-5479}
}

@article{DeepBlending2018,
  title={Deep Blending for Free-Viewpoint Image-Based Rendering},
  author={Hedman, Peter and Philip, Julien and Price, True and Frahm, Jan-Michael and Drettakis, George and Brostow, Gabriel},
  journal={ACM Transactions on Graphics (TOG)},
  volume={37},
  number={6},
  pages={257:1--257:15},
  year={2018}
}

@article{Knapitsch2017,
    author    = {Arno Knapitsch and Jaesik Park and Qian-Yi Zhou and Vladlen Koltun},
    title     = {Tanks and Temples: Benchmarking Large-Scale Scene Reconstruction},
    journal   = {ACM Transactions on Graphics},
    volume    = {36},
    number    = {4},
    year      = {2017},
}

@inproceedings{zhao2026clm,
  title={{CLM}: Removing the gpu memory barrier for 3d gaussian splatting},
  author={Zhao, Hexu and Min, Xiwen and Liu, Xiaoteng and Gong, Moonjun and Li, Yiming and Li, Ang and Xie, Saining and Li, Jinyang and Panda, Aurojit},
  booktitle={Proceedings of the 31st ACM International Conference on Architectural Support for Programming Languages and Operating Systems, Volume 2},
  pages={377--393},
  year={2026}
}

@inproceedings{lee2026gs,
  title={{GS-Scale}: Unlocking Large-Scale 3D Gaussian Splatting Training via Host Offloading},
  author={Lee, Donghyun and Jeong, Dawoon and Lee, Jae W and Yoon, Hongil},
  booktitle={Proceedings of the 31st ACM International Conference on Architectural Support for Programming Languages and Operating Systems, Volume 2},
  pages={860--875},
  year={2026}
}

@article{kerbl20233d,
  title={{3D} Gaussian Splatting for Real-Time Radiance Field Rendering},
  author={Kerbl, Bernhard and Kopanas, Georgios and Leimk{\"u}hler, Thomas and Drettakis, George},
  journal={ACM Transactions on Graphics (TOG)},
  volume={42},
  number={4},
  pages={139:1--139:14},
  year={2023}
}

@inproceedings{lin2024vastgaussian,
  title={Vastgaussian: Vast 3d gaussians for large scene reconstruction},
  author={Lin, Jiaqi and Li, Zhihao and Tang, Xiao and Liu, Jianzhuang and Liu, Shiyong and Liu, Jiayue and Lu, Yangdi and Wu, Xiaofei and Xu, Songcen and Yan, Youliang and others},
  booktitle={2024 IEEE/CVF Conference on Computer Vision and Pattern Recognition (CVPR)},
  pages={5166--5175},
  year={2024},
  organization={IEEE}
}

@inproceedings{liu2024citygaussian,
  title={{Citygaussian}: Real-time high-quality large-scale scene rendering with gaussians},
  author={Liu, Yang and Luo, Chuanchen and Fan, Lue and Wang, Naiyan and Peng, Junran and Zhang, Zhaoxiang},
  booktitle={European Conference on Computer Vision},
  pages={265--282},
  year={2024},
  organization={Springer}
}

@article{chen2024dogs,
  title={{Dogs}: Distributed-oriented gaussian splatting for large-scale 3d reconstruction via gaussian consensus},
  author={Chen, Yu and Lee, Gim Hee},
  journal={Advances in Neural Information Processing Systems},
  volume={37},
  pages={34487--34512},
  year={2024}
}

@article{wu2025blockgaussian,
  title={{Blockgaussian}: Efficient large-scale scene novel view synthesis via adaptive block-based gaussian splatting},
  author={Wu, Yongchang and Qi, Zipeng and Shi, Zhenwei and Zou, Zhengxia},
  journal={arXiv preprint arXiv:2504.09048},
  year={2025}
}

@article{hung2025lobe,
  title={{LOBE-GS}: Load-Balanced and Efficient 3D Gaussian Splatting for Large-Scale Scene Reconstruction},
  author={Hung, Sheng-Hsiang and Yen, Ting-Yu and Sun, Wei-Fang and See, Simon and Hung, Shih-Hsuan and Chu, Hung-Kuo},
  journal={arXiv preprint arXiv:2510.01767},
  year={2025}
}

@inproceedings{lee2024compact,
  title={Compact 3d gaussian representation for radiance field},
  author={Lee, Joo Chan and Rho, Daniel and Sun, Xiangyu and Ko, Jong Hwan and Park, Eunbyung},
  booktitle={Proceedings of the IEEE/CVF Conference on Computer Vision and Pattern Recognition},
  pages={21719--21728},
  year={2024}
}

@article{papantonakis2024reducing,
  title={Reducing the memory footprint of 3d gaussian splatting},
  author={Papantonakis, Panagiotis and Kopanas, Georgios and Kerbl, Bernhard and Lanvin, Alexandre and Drettakis, George},
  journal={Proceedings of the ACM on Computer Graphics and Interactive Techniques},
  volume={7},
  number={1},
  pages={1--17},
  year={2024},
  publisher={ACM New York, NY, USA}
}

@inproceedings{navaneet2024compgs,
  title={{Compgs}: Smaller and faster gaussian splatting with vector quantization},
  author={Navaneet, KL and Pourahmadi Meibodi, Kossar and Abbasi Koohpayegani, Soroush and Pirsiavash, Hamed},
  booktitle={European Conference on Computer Vision},
  pages={330--349},
  year={2024},
  organization={Springer}
}

@inproceedings{zhang2025gaussianspa,
  title={{Gaussianspa}: An "optimizing-sparsifying" simplification framework for compact and high-quality 3d gaussian splatting},
  author={Zhang, Yangming and Jia, Wenqi and Niu, Wei and Yin, Miao},
  booktitle={Proceedings of the Computer Vision and Pattern Recognition Conference},
  pages={26673--26682},
  year={2025}
}

@inproceedings{zhao2024scaling3dgaussiansplatting,
  title={On scaling up 3d gaussian splatting training},
  author={Zhao, Hexu and Weng, Haoyang and Lu, Daohan and Li, Ang and Li, Jinyang and Panda, Aurojit and Xie, Saining},
  booktitle={International Conference on Learning Representations},
  volume={2025},
  pages={35642--35661},
  year={2025}
}

@inproceedings{mallick2024taming,
  title={{Taming 3dgs}: High-quality radiance fields with limited resources},
  author={Mallick, Saswat Subhajyoti and Goel, Rahul and Kerbl, Bernhard and Steinberger, Markus and Carrasco, Francisco Vicente and De La Torre, Fernando},
  booktitle={SIGGRAPH Asia 2024 Conference Papers},
  pages={1--11},
  year={2024}
}

@inproceedings{kim2024color,
  title={Color-cued efficient densification method for 3d gaussian splatting},
  author={Kim, Sieun and Lee, Kyungjin and Lee, Youngki},
  booktitle={2024 IEEE/CVF Conference on Computer Vision and Pattern Recognition Workshops (CVPRW)},
  pages={775--783},
  year={2024},
  organization={IEEE}
}

@inproceedings{cheng2024gaussianpro,
  title={{Gaussianpro}: 3d gaussian splatting with progressive propagation},
  author={Cheng, Kai and Long, Xiaoxiao and Yang, Kaizhi and Yao, Yao and Yin, Wei and Ma, Yuexin and Wang, Wenping and Chen, Xuejin},
  booktitle={Forty-first International Conference on Machine Learning},
  year={2024}
}

@article{liu2024atomgs,
  title={{Atomgs}: Atomizing gaussian splatting for high-fidelity radiance field},
  author={Liu, Rong and Xu, Rui and Hu, Yue and Chen, Meida and Feng, Andrew},
  journal={arXiv preprint arXiv:2405.12369},
  year={2024}
}

@inproceedings{pateux2025bogauss,
  title={{Bogauss}: Better optimized gaussian splatting},
  author={Pateux, St{\'e}phane and Gendrin, Matthieu and Morin, Luce and Ladune, Th{\'e}o and Jiang, Xiaoran},
  booktitle={2025 33rd European Signal Processing Conference (EUSIPCO)},
  pages={765--769},
  year={2025},
  organization={IEEE}
}

@inproceedings{fang2024mini,
  title={{Mini-splatting}: Representing scenes with a constrained number of gaussians},
  author={Fang, Guangchi and Wang, Bing},
  booktitle={European conference on computer vision},
  pages={165--181},
  year={2024},
  organization={Springer}
}

@article{ren2024octree,
  title={{Octree-gs}: Towards consistent real-time rendering with lod-structured 3d gaussians},
  author={Ren, Kerui and Jiang, Lihan and Lu, Tao and Yu, Mulin and Xu, Linning and Ni, Zhangkai and Dai, Bo},
  journal={arXiv preprint arXiv:2403.17898},
  year={2024}
}

@inproceedings{lu2024scaffold,
  title={{Scaffold-gs}: Structured 3d gaussians for view-adaptive rendering},
  author={Lu, Tao and Yu, Mulin and Xu, Linning and Xiangli, Yuanbo and Wang, Limin and Lin, Dahua and Dai, Bo},
  booktitle={Proceedings of the IEEE/CVF conference on computer vision and pattern recognition},
  pages={20654--20664},
  year={2024}
}

@article{wang2025consistency,
  title={Consistency-preserving Gaussian splatting for block-based large-scale scene reconstruction},
  author={Wang, Mengyi and Chen, Beiqi and Pan, Shengfang and Liu, Niansheng and Su, Jinhe},
  journal={Computers \& Graphics},
  pages={104493},
  year={2025},
  publisher={Elsevier}
}

@inproceedings{xu2026cag,
  title={{CAG-GS}: Consistent Anchor Guided Gaussian Splatting for Large-scale Scene Rendering},
  author={Xu, Shijie and Dong, Qiulei},
  booktitle={Proceedings of the AAAI Conference on Artificial Intelligence},
  volume={40},
  pages={11388--11396},
  year={2026}
}

@article{liuholistic,
  title={Holistic large-scale scene reconstruction via mixed gaussian splatting},
  author={Liu, Chuandong and Wang, Huijiao and Yu, Lei and Xia, Gui-Song},
  journal={Advances in Neural Information Processing Systems},
  volume={38},
  pages={93297--93316},
  year={2026}
}

@article{zhang2026gaussians,
  title={Gaussians on a Diet: High-Quality Memory-Bounded 3D Gaussian Splatting Training},
  author={Zhang, Yangming and Xu, Jian and Li, Chaojian and Zhu, Kunxiong and Niu, Wei and Agrawal, Gagan and Zhao, Yang Katie and Wang, Jian and Lin, Yingyan Celine and Yin, Miao},
  journal={arXiv preprint arXiv:2604.20046},
  year={2026}
}

@article{fan2024lightgaussian,
  title={{Lightgaussian}: Unbounded 3d gaussian compression with 15x reduction and 200+ fps},
  author={Fan, Zhiwen and Wang, Kevin and Wen, Kairun and Zhu, Zehao and Xu, Dejia and Wang, Zhangyang},
  journal={Advances in neural information processing systems},
  volume={37},
  pages={140138--140158},
  year={2024}
}

@inproceedings{niedermayr2024compressed,
  title={Compressed 3d gaussian splatting for accelerated novel view synthesis},
  author={Niedermayr, Simon and Stumpfegger, Josef and Westermann, R{\"u}diger},
  booktitle={Proceedings of the IEEE/CVF Conference on Computer Vision and Pattern Recognition},
  pages={10349--10358},
  year={2024}
}

@inproceedings{girish2024eagles,
  title={{Eagles}: Efficient accelerated 3d gaussians with lightweight encodings},
  author={Girish, Sharath and Gupta, Kamal and Shrivastava, Abhinav},
  booktitle={European Conference on Computer Vision},
  pages={54--71},
  year={2024},
  organization={Springer}
}

@inproceedings{porter1984compositing,
  title={Compositing digital images},
  author={Porter, Thomas and Duff, Tom},
  booktitle={Proceedings of the 11th annual conference on Computer graphics and interactive techniques},
  pages={253--259},
  year={1984}
}

@article{gribb2001fast,
  title={Fast extraction of viewing frustum planes from the world-view-projection matrix},
  author={Gribb, Gil and Hartmann, Klaus},
  journal={Online document},
  year={2001}
}

@book{akenine2019real,
  title={Real-time rendering},
  author={Akenine-Moller, Tomas and Haines, Eric and Hoffman, Naty},
  year={2019},
  publisher={AK Peters/CRC Press}
}

@article{wang2004image,
  title={Image quality assessment: from error visibility to structural similarity},
  author={Wang, Zhou and Bovik, Alan C and Sheikh, Hamid R and Simoncelli, Eero P},
  journal={IEEE transactions on image processing},
  volume={13},
  number={4},
  pages={600--612},
  year={2004},
  publisher={IEEE}
}

@inproceedings{zhang2018unreasonable,
  title={The unreasonable effectiveness of deep features as a perceptual metric},
  author={Zhang, Richard and Isola, Phillip and Efros, Alexei A and Shechtman, Eli and Wang, Oliver},
  booktitle={Proceedings of the IEEE conference on computer vision and pattern recognition},
  pages={586--595},
  year={2018}
}

@article{kerbl2024hierarchical,
  title={A hierarchical 3d gaussian representation for real-time rendering of very large datasets},
  author={Kerbl, Bernhard and Meuleman, Andreas and Kopanas, Georgios and Wimmer, Michael and Lanvin, Alexandre and Drettakis, George},
  journal={ACM Transactions On Graphics (TOG)},
  volume={43},
  number={4},
  pages={1--15},
  year={2024},
  publisher={ACM New York, NY, USA}
}

@article{wang2024contextgs,
  title={{Contextgs}: Compact 3d gaussian splatting with anchor level context model},
  author={Wang, Yufei and Li, Zhihao and Guo, Lanqing and Yang, Wenhan and Kot, Alex C and Wen, Bihan},
  journal={Advances in neural information processing systems},
  volume={37},
  pages={51532--51551},
  year={2024}
}

@inproceedings{chen2024hac,
  title={{Hac}: Hash-grid assisted context for 3d gaussian splatting compression},
  author={Chen, Yihang and Wu, Qianyi and Lin, Weiyao and Harandi, Mehrtash and Cai, Jianfei},
  booktitle={European Conference on Computer Vision},
  pages={422--438},
  year={2024},
  organization={Springer}
}

@inproceedings{zhang2025sogs,
  title={{Sogs}: Second-order anchor for advanced 3d gaussian splatting},
  author={Zhang, Jiahui and Zhan, Fangneng and Shao, Ling and Lu, Shijian},
  booktitle={Proceedings of the IEEE/CVF Conference on Computer Vision and Pattern Recognition},
  pages={11167--11176},
  year={2025}
}

@inproceedings{huang2025hierarchical,
  title={A hierarchical compression technique for 3d gaussian splatting compression},
  author={Huang, He and Huang, Wenjie and Yang, Qi and Xu, Yiling and Li, Zhu},
  booktitle={ICASSP 2025-2025 IEEE International Conference on Acoustics, Speech and Signal Processing (ICASSP)},
  pages={1--5},
  year={2025},
  organization={IEEE}
}

@article{tang2024hisplat,
  title={{Hisplat}: Hierarchical 3d gaussian splatting for generalizable sparse-view reconstruction},
  author={Tang, Shengji and Ye, Weicai and Ye, Peng and Lin, Weihao and Zhou, Yang and Chen, Tao and Ouyang, Wanli},
  journal={arXiv preprint arXiv:2410.06245},
  year={2024}
}

@article{zhang2024gaussianforest,
  title={{Gaussianforest}: Hierarchical-hybrid 3d gaussian splatting for compressed scene modeling},
  author={Zhang, Fengyi and Luo, Yadan and Zhang, Tianjun and Zhang, Lin and Huang, Zi},
  journal={arXiv preprint arXiv:2406.08759},
  year={2024}
}

@inproceedings{yang2025virtualized,
  title={Virtualized 3D Gaussians: Flexible Cluster-based Level-of-Detail System for Real-Time Rendering of Composed Scenes},
  author={Yang, Xijie and Xu, Linning and Jiang, Lihan and Lin, Dahua and Dai, Bo},
  booktitle={Proceedings of the Special Interest Group on Computer Graphics and Interactive Techniques Conference Conference Papers},
  pages={1--11},
  year={2025}
}

@article{jia2026splaxel,
  title={{Splaxel}: Efficient Distributed Training of {3D} Gaussian Splatting for Large-scale Scene Reconstruction via Pixel-level Communication},
  author={Jia, Wenqi and Hu, Zhewen and Huang, Ying and Gong, Yu and Kalafatis, Stavros and Wang, Yuke and Niu, Wei and Zhang, Chengming and Li, Ang and Di, Sheng and Ji, Yuede and Fang, Bo and Yin, Miao},
  journal={arXiv preprint arXiv:2606.18588},
  year={2026},
  url={https://arxiv.org/abs/2606.18588}
}

@inproceedings{turki2022meganerf,
  title={{Mega-NeRF}: Scalable Construction of Large-Scale {NeRFs} for Virtual Fly-Throughs},
  author={Turki, Haithem and Ramanan, Deva and Satyanarayanan, Mahadev},
  booktitle={Proceedings of the IEEE/CVF Conference on Computer Vision and Pattern Recognition (CVPR)},
  pages={12922--12931},
  year={2022}
}

@inproceedings{li2023matrixcity,
  title={{MatrixCity}: A Large-scale City Dataset for City-scale Neural Rendering and Beyond},
  author={Li, Yixuan and Jiang, Lihan and Xu, Linning and Xiangli, Yuanbo and Wang, Zhenzhi and Lin, Dahua and Dai, Bo},
  booktitle={Proceedings of the IEEE/CVF International Conference on Computer Vision (ICCV)},
  pages={3205--3215},
  year={2023}
}

@article{ye2025gsplat,
  title={gsplat: An open-source library for Gaussian splatting},
  author={Ye, Vickie and Li, Ruilong and Kerr, Justin and Turkulainen, Matias and Yi, Brent and Pan, Zhuoyang and Seiskari, Otto and Ye, Jianbo and Hu, Jeffrey and Tancik, Matthew and others},
  journal={Journal of Machine Learning Research},
  volume={26},
  number={34},
  pages={1--17},
  year={2025}
}


\clearpage
\appendix

\section{Visualization of Context Compositing}
\label{app:vis_context}
\begin{figure}[!ht]
    \centering
    \includegraphics[width=\linewidth]{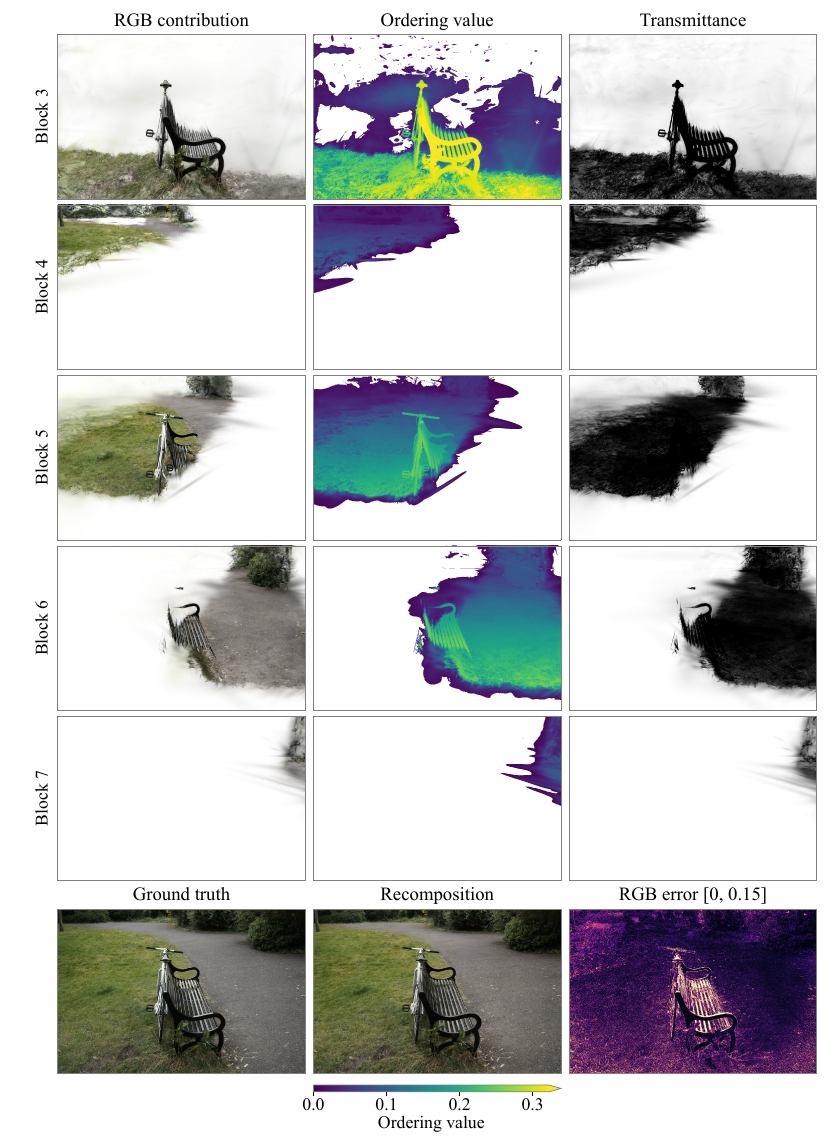}
    \caption{Per-block summaries and final composition.
    A held-out Bicycle view (\abbr{}, 30k iterations).
    The model has eight blocks; blocks 0--2 do not contribute to this view
    and are omitted.
    Rows 1--5 show block RGB, opacity-weighted inverse depth, and transmittance;
    the last row shows ground truth, recomposition, and mean absolute RGB error.
    The recomposed image shows no conspicuous seam artifacts at the displayed scale.}
    \label{fig:app_context_vis}
\end{figure}

\begin{figure}[!ht]
    \centering
    \includegraphics[width=\linewidth]{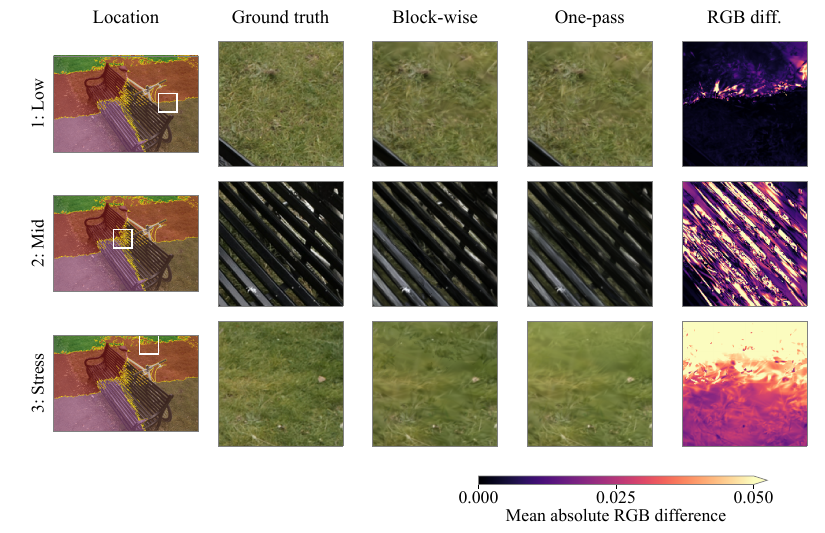}
    \caption{Boundary-region comparison on Bicycle.
    The crops compare ground truth, block-wise recomposition, and one-pass
    rendering of the same learned Gaussians.
    RGB diff shows the per-pixel absolute difference between the two renderings,
    averaged over the RGB channels.
    Yellow lines mark changes in the main contributing block.
    Low/Mid indicate local image detail; Stress shows a crop selected for large
    rendering differences.}
    \label{fig:app_boundary_stress}
\end{figure}

\paragraph{Boundary-region inspection.}
Figure~\ref{fig:app_boundary_stress} compares block-wise recomposition with
one-pass rendering of the same learned Gaussians using identical rendering settings.
The full view in Fig.~\ref{fig:app_context_vis} and the enlarged crops show
visually continuous scene structure, with no conspicuous seam artifacts at the
displayed scales. At the pixel level, the RGB difference maps reveal local
texture and brightness variations between the two rendering paths.

\section{Per-Scene Rendering Quality}
\label{app:per_scene_quality}

Table~\ref{tab:quality_full} expands the per-dataset averages of
Table~\ref{tab:quality} into per-scene numbers for all 13 scenes. On
every scene our method stays within the same PSNR/SSIM/LPIPS band as
the strongest baseline.

\begin{table*}[h]
    \centering
    \caption{Per-scene rendering quality across Tanks \& Temples,
    Deep Blending, and Mip-NeRF 360.}
    \label{tab:quality_full}
\scriptsize
\setlength{\tabcolsep}{3pt}
\renewcommand{\arraystretch}{1.10}
\resizebox{\linewidth}{!}{%
\begin{tabular}{c|ccc|ccc|ccc|ccc}
Scene & \multicolumn{3}{c|}{3DGS} & \multicolumn{3}{c|}{CLM} & \multicolumn{3}{c|}{GS-Scale} & \multicolumn{3}{c}{Ours} \\
 & PSNR$\uparrow$ & SSIM$\uparrow$ & LPIPS$\downarrow$ & PSNR$\uparrow$ & SSIM$\uparrow$ & LPIPS$\downarrow$ & PSNR$\uparrow$ & SSIM$\uparrow$ & LPIPS$\downarrow$ & PSNR$\uparrow$ & SSIM$\uparrow$ & LPIPS$\downarrow$ \\
\hline
\multicolumn{13}{l}{\textit{Tanks \& Temples}} \\
truck & 25.39 & 0.880 & 0.143 & 25.33 & 0.882 & 0.149 & 25.34 & 0.884 & 0.144 & 25.30 & 0.876 & 0.141 \\
train & 22.23 & 0.820 & 0.196 & 22.30 & 0.809 & 0.213 & 22.25 & 0.820 & 0.199 & 22.21 & 0.821 & 0.196 \\
\hline
\multicolumn{13}{l}{\textit{Deep Blending}} \\
drjohnson & 29.40 & 0.903 & 0.238 & 29.12 & 0.901 & 0.244 & 29.34 & 0.905 & 0.234 & 29.29 & 0.913 & 0.240 \\
playroom & 30.04 & 0.903 & 0.243 & 30.11 & 0.908 & 0.243 & 30.05 & 0.907 & 0.240 & 30.21 & 0.910 & 0.244 \\
\hline
\multicolumn{13}{l}{\textit{Mip-NeRF 360}} \\
bicycle & 25.23 & 0.765 & 0.210 & 25.21 & 0.764 & 0.213 & 25.53 & 0.766 & 0.199 & 25.10 & 0.756 & 0.220 \\
stump & 26.66 & 0.771 & 0.216 & 26.56 & 0.771 & 0.219 & 26.87 & 0.773 & 0.206 & 26.61 & 0.785 & 0.221 \\
garden & 27.36 & 0.864 & 0.108 & 27.37 & 0.867 & 0.108 & 27.77 & 0.873 & 0.103 & 27.29 & 0.856 & 0.106 \\
treehill & 22.51 & 0.633 & 0.327 & 22.42 & 0.632 & 0.329 & 22.88 & 0.637 & 0.313 & 22.67 & 0.633 & 0.326 \\
flowers & 21.49 & 0.603 & 0.339 & 21.57 & 0.604 & 0.337 & 21.82 & 0.601 & 0.330 & 21.37 & 0.594 & 0.338 \\
kitchen & 31.28 & 0.925 & 0.127 & 31.00 & 0.926 & 0.127 & 31.34 & 0.922 & 0.113 & 31.23 & 0.913 & 0.126 \\
room & 31.49 & 0.918 & 0.220 & 31.40 & 0.918 & 0.221 & 31.88 & 0.916 & 0.188 & 31.40 & 0.907 & 0.222 \\
counter & 28.98 & 0.906 & 0.202 & 28.93 & 0.907 & 0.201 & 29.13 & 0.905 & 0.178 & 28.78 & 0.900 & 0.201 \\
bonsai & 31.96 & 0.940 & 0.206 & 32.03 & 0.940 & 0.207 & 32.18 & 0.935 & 0.174 & 31.82 & 0.929 & 0.204 \\
\end{tabular}%
}

\end{table*}

\section{Host-Memory Usage}
\label{app:cpu_memory}
\methodName{} stores Gaussian parameters and optimizer states in host memory.
Table~\ref{tab:cpu_memory_mip360} reports peak CPU memory usage across the nine
Mip-NeRF 360 scenes. Peak usage ranges from 11.14 to 16.54\,GB, with an average
of 13.88\,GB.

\begin{table}[h]
    \centering
    \caption{Peak CPU memory usage of \abbr{} on Mip-NeRF 360 scenes.
    Values are reported in GB.}
    \label{tab:cpu_memory_mip360}
    \scriptsize
\setlength{\tabcolsep}{3.5pt}
\renewcommand{\arraystretch}{1.10}
\resizebox{\linewidth}{!}{%
\begin{tabular}{c|ccccccccc|c}
\hline
Metric & bicycle & stump & garden & treehill & flowers
& kitchen & room & counter & bonsai & Avg. \\
\hline
Peak CPU Mem. & 16.54 & 14.31 & 16.19 & 12.27 & 13.33
& 14.84 & 13.53 & 11.14 & 12.75 & 13.88 \\
\hline
\end{tabular}%
}
\end{table}

\section{Large-Scale Evaluation}
\label{app:large_scale}

We evaluate Mega-NeRF Rubble~\cite{turki2022meganerf} and MatrixCity BigCity
Aerial~\cite{li2023matrixcity} with a 4\,GB
GPU-memory budget. A run meets the budget only if its device-level peak
GPU memory stays within 4\,GB throughout training.

\paragraph{Mega-NeRF Rubble.}
Training starts from standard initialization and follows the full densification
schedule, reaching approximately 9--14M Gaussians, with up to 2.74M visible
from one view. Table~\ref{tab:large_scale_rubble} reports memory, runtime,
and rendering quality. \abbr{} completes 30k iterations within budget and
achieves 26.35\,dB PSNR, compared with 26.40\,dB for an unrestricted 3DGS
reference run.

\begin{table}[!ht]
    \centering
    \caption{Mega-NeRF Rubble. Times correspond to the reported end
    step. GS-Scale completes training but exceeds the budget; dashes denote
    unavailable quality results.}
    \label{tab:large_scale_rubble}
    \small
\setlength{\tabcolsep}{4pt}
\renewcommand{\arraystretch}{1.1}
\begin{tabular}{@{}cccccccc@{}}
\toprule
Method & \shortstack{4 GB\\budget} & \shortstack{End\\step} &
\shortstack{Peak GPU\\(GB)} & Time & PSNR$\uparrow$ & SSIM$\uparrow$ & LPIPS$\downarrow$ \\
\midrule
3DGS     & Exceeded & 600     & 4.46 & 1m\,52s & --    & --    & --    \\
CLM      & Exceeded & 5,396   & 4.09 & 5m\,00s & --    & --    & --    \\
GS-Scale & Exceeded & 30,000  & 4.77 & 2h\,09m & 25.52 & 0.811 & 0.274 \\
\abbr{}  & Met      & 30,000  & 3.71 & 2h\,28m & 26.35 & 0.861 & 0.205 \\
\bottomrule
\end{tabular}

\end{table}

\paragraph{MatrixCity BigCity Aerial.}
This fixed-model-size protocol starts from preconstructed point clouds with
15.3M, 46.0M, or 102.2M Gaussians and tests training feasibility rather than
full densification (Table~\ref{tab:large_scale_matrixcity}). At 102.2M
Gaussians, \abbr{} completes training at 3.86\,GB peak GPU memory with
25.08\,dB PSNR; an unconstrained CLM reference at the same scale achieves
25.15\,dB using approximately 20.8\,GB.

\begin{table}[!htbp]
    \centering
    \caption{MatrixCity BigCity Aerial at fixed model sizes.
    Numeric entries are peak GPU memory (GB) for completed runs within budget;
    ``Exceeded'' denotes a run exceeding 4\,GB.}
    \label{tab:large_scale_matrixcity}
    \small
\setlength{\tabcolsep}{6pt}
\renewcommand{\arraystretch}{1.1}
\begin{tabular}{@{}ccccc@{}}
\toprule
Gaussians & 3DGS & CLM & GS-Scale & \abbr{} \\
\midrule
15.3M  & Exceeded & 3.82     & 3.94     & 3.16 \\
46.0M  & Exceeded & Exceeded & Exceeded & 3.47 \\
102.2M & Exceeded & Exceeded & Exceeded & 3.86 \\
\bottomrule
\end{tabular}

\end{table}
\FloatBarrier

\section{Compositing Approximation and Its Impact}
\label{app:compositing_approximation}

\paragraph{Source of approximation.}
For fixed Gaussians and a fixed view, Eq.~\eqref{eq:block_comp} matches the
globally sorted alpha-compositing expression if each block occupies a contiguous
segment of the per-pixel sequence and the block order preserves that sequence.
Grouping consecutive terms then leaves the sum unchanged. An interleaved sequence
such as $A_1 \to B_1 \to A_2$ generally cannot be reproduced by either whole-block
order. The depth summary $D_p^k$ does not by itself guarantee correct block
ordering, even without interleaving. Thus, full-image loss supervision does not
imply equivalence to standard 3DGS compositing.

\paragraph{Interleaving frequency and reconstruction quality.}
For diagnosis only, we globally depth-sort the contributing Gaussians of the
\abbr{} representation at each pixel $p$. The score $I_p$ measures the fraction
of accumulated alpha contribution associated with blocks re-entering the
sequence after another block. This global sorting is not part of \abbr{}
training. Across all test views of the 13 scenes, 92.1\% of pixels have
$I_p<1\%$. Table~\ref{tab:interleaving_quality} compares both methods against
ground truth on the same pixel subsets, selected using the \abbr{} scores.

\begin{wraptable}{r}{0.5\textwidth}
    \centering
    \vspace{-12pt}
    \caption{Reconstruction quality by interleaving score.
    PSNR and its gap (\abbr{} minus 3DGS) are in dB.
    Thresholded subsets are nested.}
    \label{tab:interleaving_quality}
    \footnotesize
\setlength{\tabcolsep}{4pt}
\renewcommand{\arraystretch}{1.1}
\begin{tabular}{@{}ccccc@{}}
\toprule
Pixel subset & Pixels (\%) & 3DGS & \abbr{} & Gap \\
\midrule
All pixels   & 100  & 27.23 & 27.18 & $-0.05$ \\
$I_p>1\%$   & 7.9  & 24.92 & 24.82 & $-0.10$ \\
$I_p>5\%$   & 1.5  & 22.67 & 22.43 & $-0.24$ \\
$I_p>10\%$  & 0.28 & 20.31 & 19.86 & $-0.45$ \\
\bottomrule
\end{tabular}

\end{wraptable}

The magnitude of the PSNR gap grows from 0.05\,dB overall to 0.45\,dB on the 0.28\% of pixels
with $I_p>10\%$. These gaps compare separately trained models and do not isolate
compositing error. Figure~\ref{fig:app_context_vis} shows the full-view
recomposition; Fig.~\ref{fig:app_boundary_stress} instead holds the learned
Gaussians fixed and compares block-wise and one-pass rendering. The selected
stress crops reveal local texture and brightness differences, complementing
the aggregate quality measurements.

\section{Context Staleness and System Limitations}
\label{app:staleness_limitations}

\paragraph{Within-view context staleness.}
For each sampled view, we cache summaries of the visible blocks once and keep
this snapshot fixed during block updates. Earlier updates are therefore not
reflected in the context used by later blocks. With $N_{\mathrm{cap}}=0.8$M,
refreshing after every block increases training time by $7.3\times$ for
0.03\,dB higher PSNR (Table~\ref{tab:staleness_ablation}).

\begin{wraptable}{r}{0.5\textwidth}
    \centering
        \vspace{-12pt}
    \caption{Cache-refresh and densification ablations.
    Cache refresh uses the full pipeline; densification timings correspond to
    the pre-packed-layout stages in Fig.~\ref{fig:ablation_pipeline}.
    Time is in minutes and PSNR in dB.}
    \label{tab:staleness_ablation}
    \footnotesize
\setlength{\tabcolsep}{2pt}
\renewcommand{\arraystretch}{1.1}
\begin{tabular}{@{}ccccc@{}}
\toprule
Variant & Time$\downarrow$ & PSNR$\uparrow$ & SSIM$\uparrow$ & LPIPS$\downarrow$ \\
\midrule
\multicolumn{5}{c}{Cache refresh ($N_{\mathrm{cap}}=0.8$M)} \\
Once per view (\abbr{}) & 24  & 25.10 & 0.756 & 0.220 \\
After every block      & 175 & 25.13 & 0.761 & 0.210 \\
\midrule
\multicolumn{5}{c}{Densification on Bicycle} \\
Synchronous            & 78  & 25.12 & 0.757 & 0.219 \\
Asynchronous           & 40  & 25.10 & 0.756 & 0.220 \\
\bottomrule
\end{tabular}

\end{wraptable}

\paragraph{Temporary freezing during densification.}
A frozen block is re-rendered for each new view using its current parameter
snapshot; only its differentiable updates are skipped while its densified
copy is prepared. Table~\ref{tab:freeze_events} reports freeze events on
Bicycle. Skipped updates differ from elapsed iterations because the block
is not visible in every sampled view. During the densification stage,
8.9\% of updates scheduled for affected blocks are skipped; freezing occurs
only in the first half of this run. Asynchronous densification reduces
training time from 78 to 40 minutes with 0.02\,dB lower PSNR
(Table~\ref{tab:staleness_ablation}). These measurements characterize the
evaluated settings, not a bound on the effects of freezing or stale context.

\begin{wraptable}{r}{0.5\textwidth}
    \centering
            \vspace{-12pt}
    \caption{Per-event freezing statistics on Bicycle.}
    \label{tab:freeze_events}
    \footnotesize
\setlength{\tabcolsep}{3pt}
\renewcommand{\arraystretch}{1.1}
\begin{tabular}{@{}cccc@{}}
\toprule
Measurement & Mean & \makecell{95th\\percentile} & Maximum \\
\midrule
Freeze duration (s)           & 1.52 & 2.31 & 3.08 \\
Elapsed training iterations   & 18.7 & 29   & 41   \\
Skipped block updates         & 10.4 & 17   & 25   \\
\bottomrule
\end{tabular}
            \vspace{-6pt}

\end{wraptable}

\paragraph{Scope of memory control.}
Block capacity bounds active and prefetched Gaussian state, not total GPU
memory: context storage depends on image resolution and visible-block count,
while rasterization buffers depend on projected Gaussian coverage.
Parameters and optimizer states still occupy host memory
(App.~\ref{app:cpu_memory}), and CPU updates and transfers can become
bottlenecks as models grow. Smaller blocks also increase rendering and
compositing work. Thus, low GPU-memory usage does not imply low host-memory
requirements or uniformly faster training.
\clearpage


\newpage
\section*{NeurIPS Paper Checklist}
\begin{enumerate}

\item {\bf Claims}
    \item[] Question: Do the main claims made in the abstract and introduction accurately reflect the paper's contributions and scope?
    \item[] Answer: \answerYes{}
    \item[] Justification: The abstract and introduction accurately describe the paper's
scope as training-time memory reduction for 3DGS. The stated claims on bounded
memory, block-wise compositing, and asynchronous execution are supported by the
method design and experimental results, while limitations are discussed
separately.

\item {\bf Limitations}
    \item[] Question: Does the paper discuss the limitations of the work performed by the authors?
    \item[] Answer: \answerYes{}
    \item[] Justification: The paper discusses limitations in the conclusion, including the extra
no-gradient context preparation pass and the increased number of block
operations when smaller capacities are used, which leads to a memory-runtime
trade-off.

\item {\bf Theory assumptions and proofs}
    \item[] Question: For each theoretical result, does the paper provide the full set of assumptions and a complete (and correct) proof?
    \item[] Answer: \answerNA{}
    \item[] Justification: The paper does not present formal theoretical results such as
theorems or lemmas. The compositing equations are used to describe the proposed
block-wise training formulation rather than to state formal theoretical claims.

    \item {\bf Experimental result reproducibility}
    \item[] Question: Does the paper fully disclose all the information needed to reproduce the main experimental results of the paper to the extent that it affects the main claims and/or conclusions of the paper (regardless of whether the code and data are provided or not)?
    \item[] Answer: \answerYes{}
    \item[] Justification: We describe the datasets, evaluation metrics, training
settings, capacity configurations, and implementation details used in the
experiments. The main algorithmic components, including capacity-bounded
partitioning, block-wise compositing, and asynchronous CPU-GPU execution, are
specified in the method section to support reproduction of the main results.

\item {\bf Open access to data and code}
    \item[] Question: Does the paper provide open access to the data and code, with sufficient instructions to faithfully reproduce the main experimental results, as described in supplemental material?
    \item[] Answer: \answerNo{}
    \item[] Justification: The paper includes experiments requiring code, but we do
not provide an anonymized code release in the supplemental material at
submission time. The datasets used in the experiments are publicly available,
and the paper provides the main implementation details, training settings,
capacity configurations, and evaluation protocol to support reproducibility. We
plan to release a cleaned and documented implementation after publication.

\item {\bf Experimental setting/details}
    \item[] Question: Does the paper specify all the training and test details (e.g., data splits, hyperparameters, how they were chosen, type of optimizer) necessary to understand the results?
    \item[] Answer: \answerYes{}
    \item[] Justification: The paper specifies the datasets, train/test splits,
evaluation metrics, training iterations, capacity
configurations, baseline settings, and hardware used in the experiments. These
details are provided in the experimental setup and implementation sections to
support understanding and reproduction of the reported results.

\item {\bf Experiment statistical significance}
    \item[] Question: Does the paper report error bars suitably and correctly defined or other appropriate information about the statistical significance of the experiments?
    \item[] Answer: \answerNo{}
    \item[] Justification: We do not report error bars or statistical significance
tests. Due to the high computational cost of large-scale 3DGS training, each
method is trained once per scene, and we instead report per-scene results as
well as averages over multiple scenes. To ensure a fair comparison, all methods
are evaluated under the same datasets, splits, training iterations, and metric
protocol.

\item {\bf Experiments compute resources}
    \item[] Question: For each experiment, does the paper provide sufficient information on the computer resources (type of compute workers, memory, time of execution) needed to reproduce the experiments?
    \item[] Answer: \answerYes{}
    \item[] Justification: The paper reports the compute resources used in the experiments, including the GPU hardware, memory requirements, and training runtime. We also report dataset-level training time and per-scene peak GPU memory usage for the main experiments, which help characterize and compare the computational cost of the methods.
    
\item {\bf Code of ethics}
    \item[] Question: Does the research conducted in the paper conform, in every respect, with the NeurIPS Code of Ethics \url{https://neurips.cc/public/EthicsGuidelines}?
    \item[] Answer: \answerYes{}
    \item[] Justification: We have reviewed the NeurIPS Code of Ethics and believe
that the research conforms to it. The work uses public benchmark datasets and
does not involve human subjects, private data, or safety-critical deployment.

\item {\bf Broader impacts}
    \item[] Question: Does the paper discuss both potential positive societal impacts and negative societal impacts of the work performed?
    \item[] Answer: \answerYes{}
    \item[] Justification: The paper discusses both positive and negative societal
impacts. The proposed memory-bounded training framework may reduce the hardware
barrier for large-scale 3DGS training, but more efficient 3D reconstruction
could also raise privacy or misuse concerns in some applications. The work is
primarily a training-system contribution and is evaluated on public benchmark
datasets.
    
\item {\bf Safeguards}
    \item[] Question: Does the paper describe safeguards that have been put in place for responsible release of data or models that have a high risk for misuse (e.g., pre-trained language models, image generators, or scraped datasets)?
    \item[] Answer: \answerNA{}
    \item[] Justification: The paper does not release high-risk models or datasets
that require additional safeguards. The method is evaluated on public benchmark
datasets and does not involve private or scraped data.

\item {\bf Licenses for existing assets}
    \item[] Question: Are the creators or original owners of assets (e.g., code, data, models), used in the paper, properly credited and are the license and terms of use explicitly mentioned and properly respected?
        \item[] Answer: \answerYes{}{}
    \item[] Justification:
    We use publicly released benchmark datasets, including Mip-NeRF
    360~\cite{Barron_2022_CVPR}, Tanks \& Temples~\cite{Knapitsch2017},
    Deep Blending~\cite{DeepBlending2018},
    Mega-NeRF Rubble~\cite{turki2022meganerf}, and
    MatrixCity BigCity Aerial~\cite{li2023matrixcity}.
    We use the official author-provided dataset releases, cite the
    original papers, and do not redistribute the datasets.
    Tanks \& Temples is released under CC BY 4.0 with additional
    official terms restricting use to non-commercial scientific
    research. MatrixCity is released under CC BY-NC 4.0.
    For Mip-NeRF 360, Deep Blending, and Mega-NeRF Rubble, the
    official dataset release pages do not specify an explicit
    dataset-license name; we follow their author-provided usage terms.
    The official 3DGS~\cite{kerbl20233d} and
    CLM~\cite{zhao2026clm} implementations are distributed under
    the Gaussian-Splatting License,
    GS-Scale~\cite{lee2026gs} under the MIT License,
    and gsplat~\cite{ye2025gsplat} under the Apache License 2.0.


\item {\bf New assets}
    \item[] Question: Are new assets introduced in the paper well documented and is the documentation provided alongside the assets?
    \item[] Answer: \answerNA{}
    \item[] Justification: The paper does not release new datasets, models, or code
assets as part of the submission. The proposed method is documented in the
paper, and we plan to release a cleaned and documented implementation after
publication.

\item {\bf Crowdsourcing and research with human subjects}
    \item[] Question: For crowdsourcing experiments and research with human subjects, does the paper include the full text of instructions given to participants and screenshots, if applicable, as well as details about compensation (if any)? 
    \item[] Answer: \answerNA{}
    \item[] Justification: The paper does not involve crowdsourcing experiments or
research with human subjects.

\item {\bf Institutional review board (IRB) approvals or equivalent for research with human subjects}
    \item[] Question: Does the paper describe potential risks incurred by study participants, whether such risks were disclosed to the subjects, and whether Institutional Review Board (IRB) approvals (or an equivalent approval/review based on the requirements of your country or institution) were obtained?
    \item[] Answer: \answerNA{}
    \item[] Justification: The paper does not involve crowdsourcing experiments or
research with human subjects, so IRB approval or equivalent review is not
applicable.

\item {\bf Declaration of LLM usage}
    \item[] Question: Does the paper describe the usage of LLMs if it is an important, original, or non-standard component of the core methods in this research? Note that if the LLM is used only for writing, editing, or formatting purposes and does \emph{not} impact the core methodology, scientific rigor, or originality of the research, declaration is not required.
    \item[] Answer: \answerNA{}
    \item[] Justification: The core method development and experiments in this
research do not involve LLMs as important, original, or non-standard components.

\end{enumerate}

\end{document}